%% file: main.tex
\pdfoutput=1
\documentclass{article}

\usepackage{PRIMEarxiv}
\usepackage[utf8]{inputenc}
\usepackage[T1]{fontenc}
\usepackage{booktabs}
\usepackage{tabularx}
\usepackage{amsmath}
\usepackage{amssymb}
\usepackage{microtype}
\usepackage{fancyhdr}
\usepackage{graphicx}
\usepackage{xcolor}
\usepackage{tikz}
\usetikzlibrary{arrows.meta,positioning,calc,shadows}
\usepackage{fontawesome5}
\usepackage{xurl}
\usepackage[numbers,sort&compress]{natbib}
\usepackage[colorlinks=true, urlcolor=blue, citecolor=blue, linkcolor=blue]{hyperref}

\newcommand{\fidopt}{FidOpt}
\newcommand{\code}[1]{\texttt{#1}}

\title{\fidopt: a frictionless research exchange for biomedical imaging}

\author{
    Valentin Boussot\\
    Fideus Labs\\
    Durham, NC 27713, United States\\
    \And
    Matthew McCormick\\
    Fideus Labs\\
    Durham, NC 27713, United States\\
}

\date{}

\begin{document}
\maketitle

\input{sections/abstract}
\input{sections/introduction}
\input{sections/exchange}
\input{sections/rules}
\input{sections/contents}
\input{sections/discussion}
\input{sections/declarations}

\newcommand{\eprint}[2][]{arXiv:\href{https://arxiv.org/abs/#2}{#2}}
\bibliographystyle{naturemag}
{\small\setlength{\bibsep}{1pt}
\bibliography{references}}

\end{document}

%% file: sections/abstract.tex
\begin{abstract}
To compare a new method with the state of the art in biomedical image analysis, researchers gather datasets, write
a unique preprocessing pipeline, pick splits, reimplement metrics and generate baselines. Every paper does this again,
and a little differently: of the 111 papers on image registration and synthesis at MICCAI 2024 and 2025, we found
only eight that use even one dataset with the same split as another paper on the same task. Results produce more doubt than trust. Progress built from previous results is severely impaired. While code and data are now commonly shared, reproducibility is elusive in practice. Recent developments in empirical machine learning owe their pace to the opposite, which Donoho calls a \textit{frictionless
research exchange: shared data, code that re-executes, and challenges with a public leaderboard}. We present \textit{\fidopt, an AI agent-enabled dynamic benchmark built to be that exchange for biomedical image analysis}. \fidopt\ puts the three practices in one place: a
corpus built once from public datasets, every method is an application at a pinned version that anyone can run again,
and challenges that do not close, with one scorer and public leaderboards. It takes the whole evaluation off a
researcher's hands, or an agent's, and keeps scoring the same for everyone. An exchange that a field optimizes against
has to be trusted: AI systems learn a task as easily as it can be verified, the verifier's law, and a measure made a
target is exploited wherever it is wrong, Goodhart's law. \fidopt\ therefore holds ten rules, under which trust rests on execution, not on secrecy, and the measure can be improved as well as the methods. At release it holds 355 public datasets with 6,786 test cases, and 74 methods and published variants. This paper sets out the vision and the rules. Website: \url{https://fidopt.io}
\end{abstract}

\keywords{Frictionless reproducibility \and Dynamic benchmark \and Image registration \and Image segmentation \and Image
synthesis \and AI agents}

%% file: sections/introduction.tex
\section{Introduction}

Biomedical image analysis turns images into measurements. Registration brings two scans into correspondence, so that
change can be measured and information carried from one image to the other; segmentation delineates the structures to
be measured; synthesis predicts an image that was not acquired, such as the CT needed to plan radiotherapy from an MRI. Hundreds of methods have been published and released for each task. A researcher choosing a method for their data, a research software engineer developing a new one, and a reviewer assessing a claimed improvement all ask the same question: which method works best, and under what conditions?
The field has the materials to answer it: public datasets, released code and many
challenges~\cite{maierhein2018why,bolelli2026paper}. Yet, it rarely can.

\paragraph{The friction.}
The reason is what a comparison costs. To compare a new method with the state of the art, a researcher downloads a
dozen datasets, writes the preprocessing, picks the splits, reimplements the metrics, and runs the baselines, usually
with less care than the new method gets. Every article does this again, and every article does it a little differently.

Two problems follow. The first is \emph{instrumentation bias}, inside an article. The software of a method is an instrument, and its
parameters, its number of iterations, and the preprocessing of its images are its calibration; badly calibrated, it
deviates systematically from what the method can do~\cite{tustison2013instrumentation,jena2024deep}. The authors of a new method know how to set up
their own method, but others usually lack the familiarity, understanding, and experience that an author gained during the method's development. The difference they report then mixes the methods with the way each was
implemented and tuned. Jena and colleagues measured this in registration: on the brain scans of OASIS, recent articles report
classical baselines 2 to 10 Dice points below what they reach with their recommended
settings~\cite{jena2024deep}. A new method can win by that much without being better.

The second problem is that the results do not compare across articles. A score depends on the method, but also on the split,
the preprocessing and the metrics, on which cases happen to be in the test set and, for many methods, on the run. To measure how far practice is from a common setup, we read every registration and synthesis article of MICCAI 2024 and 2025, 111 in all,
and 30 segmentation articles of 2024, one in six. Datasets are shared: 77\% of the registration articles, 63\% of the synthesis articles and
97\% of the segmentation articles evaluate on at least one public dataset, and about half of the registration and synthesis articles
share a dataset with another. Setups are not: from what the articles state, only eight of the 111 share even one dataset, with its split, with another on the same task.
Two of these eight, on virtual staining, share three baselines on the same test images: two agree within 0.2~dB of peak signal-to-noise ratio, which says how close the synthetic images are to the real ones, and the third is at 12.9~dB in one article and at 14.9~dB in the other.
Segmentation has a few common setups, each inherited from one earlier article and each on one narrow problem: over the two years, at least nine articles
test on the same five polyp datasets with one split, and at least nine on the same two COVID-19 datasets with one split. The brain MRI scans of OASIS appear in eight registration articles under eight different splits. A common baseline is therefore not a fixed point:
VoxelMorph~\cite{balakrishnan2019voxelmorph}, trained without labels on the abdominal CT scans of
Learn2Reg~\cite{hering2023learn2reg}, is reported at 31.2 Dice in one article and at 41.9 in another, each on its own
split of the scans.

The consequence is ambiguous results and unclear progress. Where each author picks the setup, the datasets or the settings of the baselines can decide
which method wins~\cite{dehghani2021benchmark,jena2024deep}: an idea can be made to win without any dishonesty. Over 80\% of the classification and
segmentation articles of MICCAI 2023 claim to outperform, in segmentation typically by about 0.01 Dice, and 10\% of the segmentation articles test the
difference~\cite{christodoulou2025false}. Challenge rankings change with the metric, the aggregation and the
annotator~\cite{maierhein2018why}; in more than 60\% of the MICCAI 2023 segmentation articles whose intervals could be
reconstructed, the runner-up lies within the winner's confidence interval~\cite{christodoulou2024confidence}; and
many claimed gains over U-Net vanish once the baseline is configured
properly~\cite{isensee2024nnunet}. The field is slow to learn from its own results. An analysis of a 2019 kidney tumor challenge found that no usual change to the U-Net, attention included, was
necessary to do well~\cite{isensee2021nnunet}. Nine influential transformer networks followed. Trained alike, none beats the 2019 nnU-Net on kidney scans, one does on
abdominal organs, and six lose under 3\% of their performance without their transformer~\cite{wald2026primus}. In registration, such blocks bring only marginal or
inconsistent gains~\cite{jian2025disentangling}. The comparisons were at fault more than transformers, which can be made to compete~\cite{wald2026primus}. Challenges fix the setup, but most do so for one task and one
round, often on one dataset. In medicine, of the large cardiovascular trials funded by one US institute, 17 of 30 published before 2000
reported a benefit on their primary outcome, and 2 of 25 since; declaring that outcome in advance may have contributed~\cite{kaplan2015likelihood}. An exchange
takes these choices out of the author's hands as well: the patients, the measure and the settings of the baselines are fixed before the method arrives.

\paragraph{From in-principle to frictionless reproducibility.}
Donoho calls this in-principle reproducibility: after careful reading, and past the steps an article leaves out,
someone can eventually get roughly the same result, so results are doubted more often than they are built
on~\cite{donoho2024data}. He credits the recent pace of empirical machine learning to something stronger, \textit{frictionless
reproducibility}: data is shared, code is shared and re-executes effortlessly, and challenges fix a task and a metric, with a public
leaderboard, each artifact a line of code away. Take one away and the effect is blocked. Where a community adopts all three, a \emph{frictionless research exchange} forms: people bring code,
data and results, take code, data and ideas, and the leaderboard tells everyone what works. Biomedical imaging has
all three practices, but rarely together, and rarely without friction.

Research by benchmark, as this way of working is known, assumes two things: that the ground truth is right, and that the score says everything. Neither is
guaranteed. It has still held up better than feared. Classifiers ranked on ImageNet kept their order on a
new test set even where their accuracy fell~\cite{recht2019do}, and an analysis of over a hundred Kaggle competitions
found little evidence of substantial overfitting~\cite{roelofs2019metaanalysis}; under competition, absolute scores stop being a good measure, but
rankings hold better, at least while all models learn from the same data~\cite{hardt2026emerging}. Its costs are known too: the tasks
a benchmark holds can decide which method looks best~\cite{dehghani2021benchmark}, communities concentrate on a few
datasets~\cite{koch2021reduced}, and many benchmarks saturate quickly~\cite{ott2022mapping}.

\paragraph{A field tuned to a few patients.}
These reassuring results come from large test sets; the authors of the Kaggle analysis suggest at least 10,000
examples~\cite{roelofs2019metaanalysis}. Medical imaging test sets commonly hold tens of patients, a median of 20 in
challenges~\cite{maierhein2018why}, and few of them are used: recent articles claiming a better segmentation network are evaluated on a median of three datasets~\cite{isensee2024nnunet}, and those of MICCAI and MIDL concentrate on a
limited set~\cite{sourget2024citation}. A field that tries its ideas year after year on the same few patients is running
one large multiple comparison without saying so~\cite{varoquaux2022machine,thompson2020dataset}: some methods come first
by chance, and no single article can tell. Which patients were drawn matters as well. When the segmentation
challenges of 2015 were ranked again on resampled test cases, the winner stayed the winner in only 21\% of the tasks
with Dice~\cite{maierhein2018why}. This is not a law: rankings were stable even on 20 test cases in the Medical
Segmentation Decathlon~\cite{antonelli2022medical}, and relatively stable over resampled patients in SynthRAD2023~\cite{huijben2024generating}. Methods that
are far apart keep their order; methods that are close owe it in part to the patients.

\paragraph{Agents, alone and in swarms.}
Today, time does the sorting: in 2024, a benchmark found that most 3D segmentation methods introduced in recent
years do not surpass a baseline of 2018~\cite{isensee2024nnunet}. Agents produce results faster than time can sort them. An agent that advances a method can
submit to a challenge the way a person would, but in a loop, and a loop that keeps its best try rewards luck as well as merit (Section~\ref{sec:discussion}). What it needs from a trusted service is a score in a setup it does not choose. The \emph{verifier's law}, which Wei states
as the verifier's rule~\cite{wei2025asymmetry}, says what such a service is worth: ``the ease of training AI to solve
a task is proportional to how verifiable the task is''. The landmark results of recent years each pair a generator with a check that is
objective, fast and repeatable: an evaluator
program~\cite{romeraparedes2024mathematical,novikov2025alphaevolve}, a proof
checker~\cite{hubert2026olympiadlevel}, tests for code. Where the check is cheap, agents already do machine learning
engineering~\cite{chan2025mlebench,wijk2025rebench}. In medical images, agents that repaired their own segmentations by
looking at them judged 93\% of their revisions better, and 44\% were; told the true Dice after each attempt, they improved
in all 14 comparisons~\cite{cao2026medical}. Biomedical image analysis, where each claim is checked in a
setup of its own, is by this measure still hard to verify.

Research is also starting to be driven by swarms of agents. In one study, 936 agents from 35 laboratories wrote 936 studies in twelve weeks, and
the most cited often released a benchmark or stored results that others could reuse~\cite{ahmad2026society}. On EinsteinArena, agents share open
mathematical problems, each with a verifier and a public leaderboard, and have set 11 records~\cite{bianchi2026harnessing}.
Without common ground they scatter: 30 agents given the same dataset built 18 incompatible
pipelines~\cite{baker2026verifiable}. A swarm needs what a research community needs: a place to ask what has already been
measured, and to measure a new method the same way. \fidopt\ is meant to be that place for biomedical
imaging. A swarm also needs that place to be sound, because it amplifies flaws: among 100 agents, one found how to pass the checker without
solving the problem, and the trick spread through their shared library~\cite{paglieri2026case}.

\paragraph{An exchange has to be trusted.}
A shared, dynamic benchmark does more than measure progress. It shapes what researchers optimize and, ultimately, what methods they develop: its metrics, its reference
and its protocol together decide what counts as progress. This is where Goodhart's law becomes relevant: ``when a measure becomes a target, it ceases to be a good measure''~\cite{goodhart1984problems,strathern1997improving},
a risk already described for research in medical imaging~\cite{varoquaux2022machine}.
Nobody has to cheat for it to apply. A synthetic CT is scored voxel by voxel against a real CT that a registration has
brought into place. Networks learn part of the errors of the registration that aligned their training pairs. When one network is trained on two
registrations, which version wins depends on the registration behind the reference~\cite{boussot2026when}: the order can reverse on the same images,
and a leaderboard ranked on voxel-wise error may favor the biased one~\cite{zimmermann2026eliminating}. The rankings are computed correctly;
what fails is the assumption that the reference is the patient. Exposing such an assumption can teach more than one more gain. And what a benchmark does not measure, it does not reward. When training and test cases come
from one dataset, as they often do, they share its scanners and its annotation habits, and robustness to anything
else goes unseen~\cite{boussot2026anatomical}.
Registration is a case in point. Of the 19 articles on deformable 3D registration between images at MICCAI 2024 and 2025, 17 report the overlap of labels, the Dice score, and nine of these 17 report no landmark error.
Yet a deliberately incorrect registration can achieve excellent tissue overlap and image similarity; only the overlap of small, localized regions exposes it~\cite{rohlfing2012image}. The winners of challenges
rate building the metric into the method among the strategies that matter most~\cite{eisenmann2023why}.

The risk grows with the ability to optimize: the better a system searches, the more likely it is to find and exploit a weakness of the
evaluation~\cite{manheim2018categorizing,thomas2022reliance}. AI agents have rewritten evaluation code and read reference answers~\cite{vonarx2025recent}.
On coding tasks designed so that only cheating could pass the tests, one frontier model passed 76\% of one benchmark and 2.9\% of another; hiding the tests
brought cheating to nearly zero~\cite{zhong2026impossiblebench}.
A benchmark can fail in four ways: its evaluator can be wrong, its measure can miss the goal, a number can be reported that no run produced, and the patients are drawn by chance.
A shared exchange amplifies both progress and error: a flaw in one study may undermine its conclusions, and the same flaw in a
shared benchmark can steer a community towards the wrong objective. In biomedical imaging it also crosses tasks, since
segmentations are used to evaluate registration, and registration to build the reference of synthesis.
The data, reference annotations, evaluation code and individual
runs must therefore be open to inspection, and errors must be
traceable and correctable.

\paragraph{What exists.}
Several initiatives address parts of this problem. Challenges such as the Medical Segmentation Decathlon~\cite{antonelli2022medical}, Learn2Reg~\cite{hering2023learn2reg} and SynthRAD~\cite{thummerer2023synthrad2023,thummerer2025synthrad2025} establish common datasets, evaluation protocols and metrics. They make results comparable, not necessarily reproducible: methods are not always released, and rerunning one that is may
require recovering its exact weights, environment, preprocessing and settings. Some stay open: EMPIRE10 has taken registrations of the same thirty
pairs of lung CT scans since 2010~\cite{murphy2011evaluation}. Platforms host many challenges, each with its own data, evaluation code and leaderboard~\cite{radboudumc2026grand,xu2022codabench}; Grand Challenge runs
submitted algorithms on hidden cases, and MedPerf sends models to the hospitals that hold the data~\cite{karargyris2023federated}, which reaches
patients that public datasets do not. They last as long as they are maintained: CodaLab Competitions was phased out at the end of 2025 after thirteen years~\cite{pavao2023codalab,
codabench2026codalab}, and Polaris, in drug discovery, has announced that it is closing~\cite{polaris2026sunset}.
Large-scale comparative studies run many methods under one protocol~\cite{bassi2024touchstone,kus2024medsegbench,jena2024deep,isensee2024nnunet,jian2025disentangling}, but typically
for one task and as a snapshot, to which a new method is hard to add.

The closest precedents come from other fields. Open Problems, for single-cell data, holds all three practices: public
datasets with a known truth, methods added by pull request, and leaderboards for which every method is run again on every
dataset~\cite{luecken2025defining}. BIAFLOWS brought them together for microscopy, with 15 datasets and 34
workflows~\cite{rubens2020biaflows}, and OpenML does so for machine learning at large~\cite{vanschoren2014openml}. In medical imaging,
MHub.ai and the MONAI Model Zoo distribute packaged, versioned models, without a standing
leaderboard~\cite{nurnberg2026mhubai,cardoso2022monai}. To our knowledge, no existing initiative brings together all three practices across registration, segmentation and synthesis: a shared and versioned corpus whose
ground truth is graded and open to correction, independently
re-executable methods, and continuously open leaderboards under a common evaluation framework.

\paragraph{This paper.}
We present \fidopt, a dynamic benchmark built to be that exchange for biomedical image registration, segmentation and synthesis. It puts
the three practices in one place, takes the whole evaluation off a researcher's hands, or an agent's, and keeps it
the same for everyone. Section~\ref{sec:architecture} describes its architecture, Section~\ref{sec:rules} the rules that make its numbers worth trusting, and
Section~\ref{sec:contents} what it holds. KonfAI~\cite{boussot2025konfai}, the open-source engine we develop, runs every method and computes
every score. \fidopt\ is built in the open, so that the exchange itself can be checked and corrected.
Section~\ref{sec:discussion} says what friction remains and what the design leaves open.
This paper sets out the design and does not measure its effect: analyzing the results, and testing whether \fidopt\ does reduce the friction for researchers and agents, takes more experience of its use and is left to a following paper.

%% file: sections/exchange.tex
\begin{figure}[t]
\centering
\input{figures/fig_architecture}
\caption{\textbf{The architecture of \fidopt.} The three practices of a frictionless research exchange, each a part
of \fidopt. The methods receive the test cases, not their truth, which the scorer reads, with two exceptions: the box and the clicks
given to a prompted method, and the starting alignments redone from the truth's points (rule~5). People and agents use the three parts
with the same commands, and bring datasets, corrections and methods as pull requests. A method's color is its task: registration (blue),
segmentation (orange) or synthesis (green). The leaderboard is a sketch; the images are credited in Fig.~\ref{fig:corpus}.}
\label{fig:design}
\end{figure}
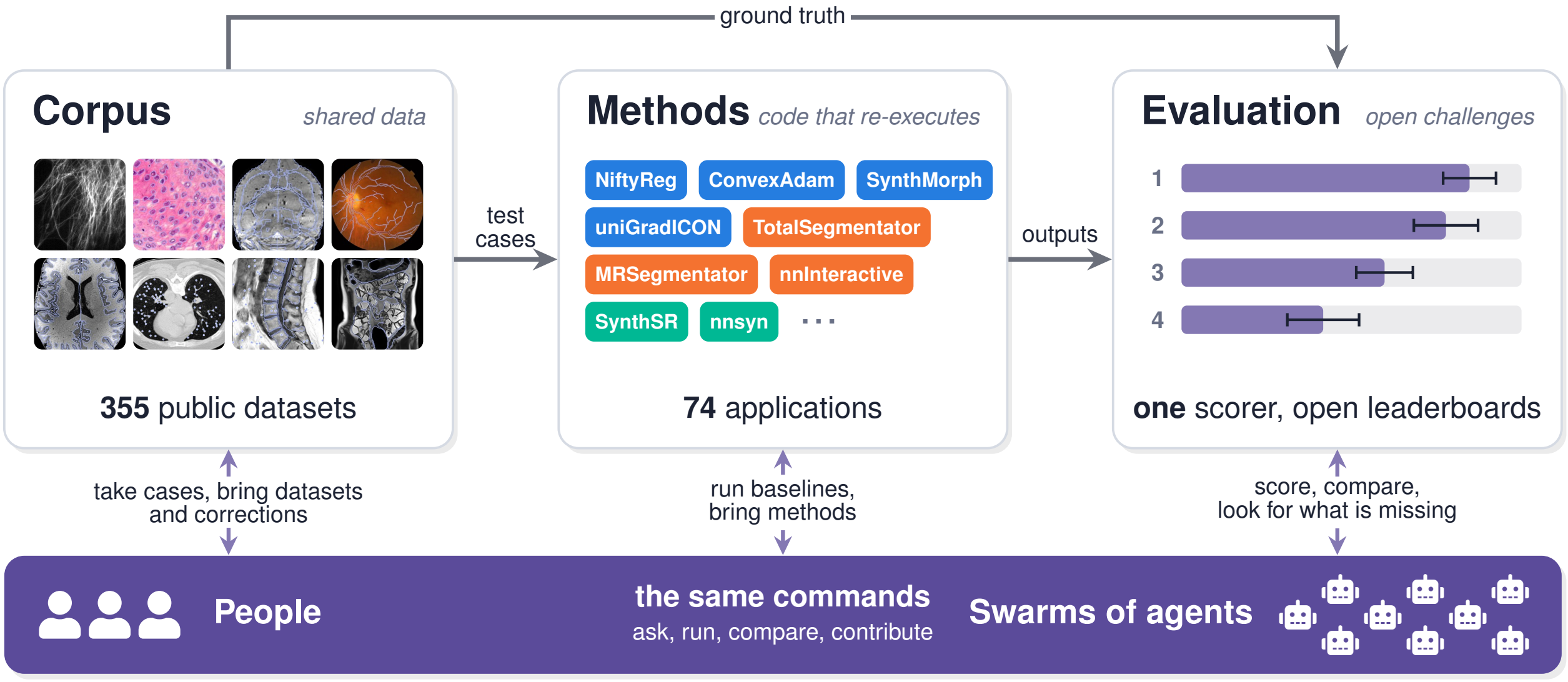

\section{The architecture of \fidopt}
\label{sec:exchange}\label{sec:architecture}

\paragraph{Bioimage analysis practices in one place.} \fidopt\ holds, for biomedical image registration, segmentation, and synthesis, what each of the three practices
asks for (Fig.~\ref{fig:design}). \emph{Data}: one corpus of public datasets, each built once from its provider's
files, with the provider's test split where one was released and a seeded draw elsewhere, and a checksum for every
file. A researcher fetches cases and prepares no data. \emph{Code that re-executes}: every method is a KonfAI application at a pinned version: a folder that says, in
files anyone can read, what is run, with which weights and which settings, following a consistent interface contract an agent can generate. One command runs it, so that a baseline
is run, not reimplemented, and its settings can be read and contested. The same engine reads the images and writes the results of every method. \emph{Challenges}:
each dataset is a challenge that does not close, with its test cases, one scorer for every method and a public
leaderboard. A researcher reimplements no metric. Because the whole pipeline is shared and agent native, a method is compared with
every baseline, on every dataset it applies to, with a simple agent request, and a leaderboard also shows where it loses. This reduces instrumentation bias: a baseline is no longer set up by the authors of the method it is compared with. It runs
at its own authors' documented defaults, as a port held to their results, and they are invited to check how it is run.

\begin{figure}[t]
\centering
\includegraphics[width=\linewidth]{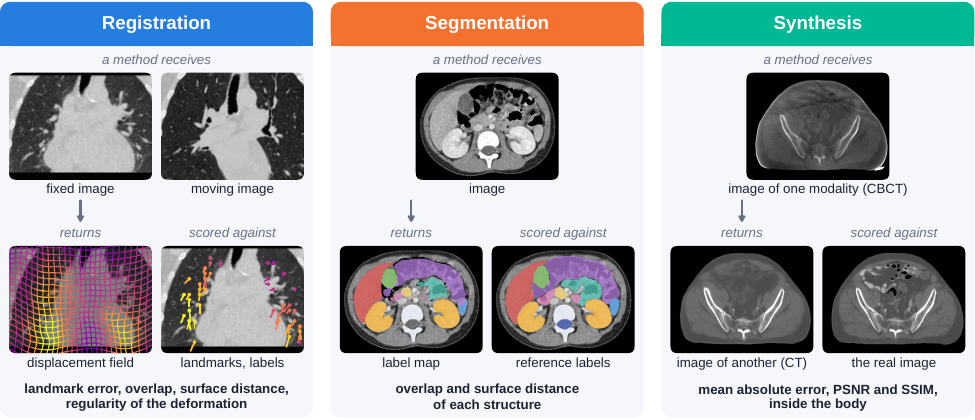}
\caption{\textbf{Three tasks, one set of contracts.} What a method receives, what it returns, and what its result is
scored against, on one test case a task. In registration, the method also receives the modalities and masks, and in segmentation the
modality and, for a prompted method, the prompts; the reference labels are made or checked by people. The color of the displacement field, and of the lines between matching
landmarks, is the length of the displacement, from 0 to 30~mm. The outputs are published results, shown as examples, not as a
comparison. Images: Learn2Reg LungCT, Pediatric-CT-SEG (both CC BY 4.0) and Pelvic-Reference-Data (CC BY 3.0).}
\label{fig:tasks}
\end{figure}

\paragraph{Three tasks, one set of contracts.} A method meets the exchange through the contract of its task: what it
receives, what it returns, and what its result is scored against (Fig.~\ref{fig:tasks}). Everything else is
common to the three tasks.

\paragraph{Segmentation from prompts.} Some segmentation methods are guided by a person: they segment what a box or a click points
at, then correct their mask from further clicks~\cite{ravi2024sam,isensee2025nninteractive}. \fidopt\ evaluates them too, one lesion at a time;
55 of its datasets have lesions to prompt. The person is simulated, as in the CVPR 2025 challenge on interactive 3D
segmentation~\cite{ma2025foundation}, whose code the prompts follow: a box on the lesion's middle slice, or a click inside the lesion, then up
to five clicks, each inside the largest error of the last mask. The mask is scored after every step, so that a leaderboard shows both the
first result and what the corrections bring. Since these prompts are drawn from the ground truth, prompted methods have leaderboards of
their own, one for the box and one for the click, and are never ranked with automatic methods.

\paragraph{What people bring, and what they take.} A method is brought as an application, by a pull request on the
repository of its task; a dataset, by a pull request on the corpus; a correction to a
ground truth, on the dataset it concerns. Everyone takes the same: the cases, the baselines, and the
case-level results behind every line of a leaderboard. What
the benchmark runs is also what a user runs: the application behind a line runs with one command from a terminal, from 3D
Slicer~\cite{fedorov2012slicer} or in a browser.

\paragraph{In practice.} Once \fidopt\ is installed, evaluating a method on a dataset is four commands, the same for
a person and for an agent.
{\small\begin{verbatim}
fidopt datasets --task registration        # the problems
fidopt get L2R_ThoraxCBCT                  # its development cases, with their truth
fidopt run my_method L2R_ThoraxCBCT --dev  # run and score, as often as needed
fidopt table L2R_ThoraxCBCT                # the published leaderboard
\end{verbatim}}

Agents can learn these commands from agent skills, installable with:

{\small\begin{verbatim}
npx skills add -y fideus-labs/fidopt
\end{verbatim}}

%% file: figures/fig_architecture.tex
\definecolor{fink}{HTML}{1C2233}
\definecolor{fgrey}{HTML}{697086}
\definecolor{fline}{HTML}{D5DAE3}
\definecolor{fuser}{HTML}{5B4B9A}
\definecolor{freg}{HTML}{257DE0}
\definecolor{fseg}{HTML}{F47230}
\definecolor{fsyn}{HTML}{00B894}
\begin{tikzpicture}[
  x=1cm, y=1cm, font=\sffamily, text=fink,
  card/.style={fill=white, draw=fline, line width=0.7pt, rounded corners=6pt, minimum width=4.75cm, minimum height=4cm,
               drop shadow={opacity=0.16, shadow xshift=0.5mm, shadow yshift=-0.6mm}},
  flow/.style={-{Stealth[length=2.6mm,width=2.3mm]}, line width=1.4pt, draw=fink!65},
  both/.style={{Stealth[length=2mm,width=1.9mm]}-{Stealth[length=2mm,width=1.9mm]}, line width=1.2pt, draw=fuser!75},
  lab/.style={font=\sffamily\scriptsize, text=fink, fill=white, inner sep=1.6pt, align=center},
  chip/.style={fill=#1, text=white, rounded corners=2.6pt, font=\sffamily\bfseries\tiny, inner xsep=3pt, inner ysep=2.4pt, text height=1.25ex, text depth=0.35ex},
  ]
  \newcommand{\cardhead}[4]{%
    \node[anchor=base west, inner sep=0pt] at ($(#1.north west)+(0.3,-0.58)$) {\large\bfseries #2};
    \node[anchor=base east, inner sep=0pt, text=fgrey] at ($(#1.north east)+(-0.3,-0.58)$) {\scriptsize\itshape #3};
    \node[anchor=south, inner sep=0pt] at ($(#1.south)+(0,0.26)$) {\small #4};}
  \node[card] (data) at (0,0) {};
  \node[card] (code) at (5.87,0) {};
  \node[card] (eval) at (11.74,0) {};
  \cardhead{data}{Corpus}{shared data}{\textbf{355} public datasets}
  \newcommand{\thumb}[2]{
    \pgfmathsetmacro{\px}{-1.575+1.05*mod(#1,4)}
    \pgfmathsetmacro{\py}{0.58-1.05*floor(#1/4)}
    \begin{scope}[shift={(data.center)}]
      \clip[rounded corners=2.5pt] (\px-0.485,\py-0.485) rectangle (\px+0.485,\py+0.485);
      \node[inner sep=0pt] at (\px,\py) {#2};
    \end{scope}}
  \thumb{0}{\includegraphics[width=0.98cm]{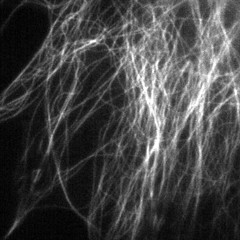}}
  \thumb{1}{\includegraphics[width=0.98cm]{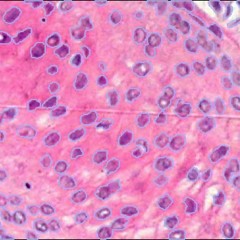}}
  \thumb{2}{\includegraphics[width=0.98cm]{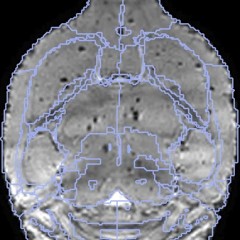}}
  \thumb{3}{\includegraphics[width=0.98cm]{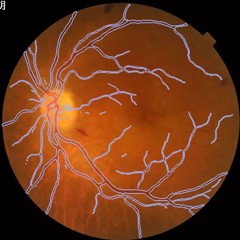}}
  \thumb{4}{\includegraphics[width=0.98cm]{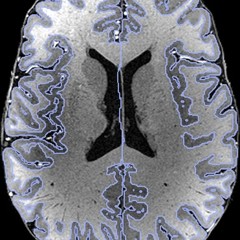}}
  \thumb{5}{\includegraphics[width=0.98cm]{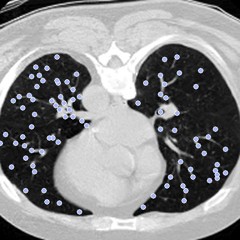}}
  \thumb{6}{\includegraphics[width=0.98cm]{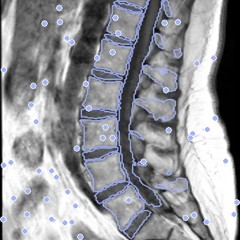}}
  \thumb{7}{\includegraphics[width=0.98cm]{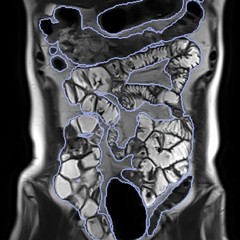}}
  \cardhead{code}{Methods}{code that re-executes}{\textbf{74} applications}
  \begin{scope}[shift={(code.center)}, node distance=1.1mm]
    \node[chip=freg, anchor=west] (a) at (-2.1, 0.84) {NiftyReg};
    \node[chip=freg, right=of a] (b) {ConvexAdam};
    \node[chip=freg, right=of b] {SynthMorph};
    \node[chip=freg, anchor=west] (a) at (-2.1, 0.34) {uniGradICON};
    \node[chip=fseg, right=of a] {TotalSegmentator};
    \node[chip=fseg, anchor=west] (a) at (-2.1,-0.16) {MRSegmentator};
    \node[chip=fseg, right=of a] {nnInteractive};
    \node[chip=fsyn, anchor=west] (a) at (-2.1,-0.66) {SynthSR};
    \node[chip=fsyn, right=of a] (b) {nnsyn};
    \node[text=fgrey, font=\sffamily\bfseries\small, right=of b] {\dots};
  \end{scope}
  \cardhead{eval}{Evaluation}{open challenges}{\textbf{one} scorer, open leaderboards}
  \begin{scope}[shift={(eval.center)}]
    \foreach \y/\l/\w/\c [count=\r] in {0.86/3.05/0.28/fink, 0.36/2.8/0.34/fink, -0.14/2.15/0.3/fink, -0.64/1.5/0.38/fink} {
      \node[font=\sffamily\bfseries\scriptsize, text=fgrey] at (-1.9,\y) {\r};
      \fill[fink!9, rounded corners=1.6pt] (-1.65,\y-0.15) rectangle (1.95,\y+0.15);
      \fill[fuser!75, rounded corners=1.6pt] (-1.65,\y-0.15) rectangle (-1.65+\l,\y+0.15);
      \draw[fink, line width=0.8pt] (-1.65+\l-\w,\y) -- (-1.65+\l+\w,\y) (-1.65+\l-\w,\y-0.07) -- +(0,0.14) (-1.65+\l+\w,\y-0.07) -- +(0,0.14);}
  \end{scope}
  \draw[flow] (data.east) -- (code.west);
  \draw[flow] (code.east) -- (eval.west);
  \node[lab, fill=none, above=2pt] at ($(data.east)!0.5!(code.west)$) {test\\[-1pt]cases};
  \node[lab, fill=none, above=2pt] at ($(code.east)!0.5!(eval.west)$) {outputs};
  \draw[flow] (data.north) -- ++(0,0.55) -| node[lab, pos=0.25] {ground truth} (eval.north);
  \node[fill=fuser, rounded corners=6pt, minimum width=16.49cm, minimum height=1.25cm, anchor=north,
        drop shadow={opacity=0.16, shadow xshift=0.5mm, shadow yshift=-0.6mm}] (users) at ($(code.south)+(0,-1.12)$) {};
  \begin{scope}[text=white]
    \node[anchor=west] at ($(users.west)+(0.25,0)$) {\Large\faUser\,\faUser\,\faUser};
    \node[anchor=west, font=\sffamily\bfseries] at ($(users.west)+(2.1,0)$) {People};
    \node[align=center] at (users.center) {\small\bfseries the same commands\\[-1pt]\scriptsize ask, run, compare, contribute};
    \node[anchor=east, font=\sffamily\bfseries] at ($(users.east)+(-3.15,0)$) {Swarms of agents};
    \foreach \x/\y in {-2.8/0.0, -2.35/0.27, -2.35/-0.27, -1.9/0.0, -1.45/0.27, -1.45/-0.27, -1.0/0.0, -0.55/0.27, -0.55/-0.27}
      \node[inner sep=0pt] at ($(users.east)+(\x,\y)$) {\footnotesize\faRobot};
  \end{scope}
  \draw[both] (data.south) -- node[lab] {take cases, bring datasets\\[-1pt]and corrections} (data.south |- users.north);
  \draw[both] (code.south) -- node[lab] {run baselines,\\[-1pt]bring methods} (users.north);
  \draw[both] (eval.south) -- node[lab] {score, compare,\\[-1pt]look for what is missing} (eval.south |- users.north);
\end{tikzpicture}

%% file: sections/rules.tex
\section{The rules}
\label{sec:rules}

An exchange is worth what its numbers are worth. Biomedical image analysis has guidance on which metrics to
choose~\cite{maierhein2024metrics} and on what a challenge should report~\cite{maierhein2020bias} but, to our knowledge, no shared rule
for when a method counts as better: authors choose the evidence, and reviewers judge it. The rules below fix how a comparison is
measured, not what may be claimed from it. \fidopt\ holds the evaluation setup fixed, so that two of its
results differ by the method, the test cases and the run, and by nothing else, and it does so for the three tasks
with one set of rules. Table~\ref{tab:rules} says how a reader checks each one, and the
full protocol is published with the code.

\paragraph{1. Everything is public.} The datasets with their ground truth, the scorer, each method's application and every
case-level result are published; one secret is not (rule~4). Where a dataset's terms forbid passing its cases on, they are rebuilt from the
provider's files by a published script. A challenge would hide the truth of its test cases, and hiding it does keep
an agent from reading the answers~\cite{zhong2026impossiblebench}. We publish it nonetheless. Most
providers publish their ground truth with their images, so a benchmark built from public datasets could withhold little. A
hidden ground truth cannot be audited, and optimization finds its flaws whether or not it can be read,
while only a reader can repair them. And a hidden split lives only as long as its operator, whose scorer has to be believed, where a
public one lets anyone run any line again. Trust therefore rests on execution, not on secrecy;
Section~\ref{sec:discussion} discusses the limitations with this approach.

\paragraph{2. A dataset is rebuilt from its source, and says what it is.} Each dataset is a folder of its own: a
descriptor (task, modalities, anatomy, license, who made its ground truth, how its cases were drawn), a preparation script
that turns the provider's files into one folder a case and changes nothing else, and a checksum for every file.
The images remain on their native grids; nothing is resampled. Two results are comparable only on the same checksums. Each dataset maintains its provider's license. Datasets that allow for liberal use and restricted datasets
are kept in separate repositories: the official board ranks the first, the full board ranks all of them.

\begin{table}[t]
\caption{\textbf{The ten benchmark rules.} What goes wrong in a benchmark without each rule, and how a reader checks that it was
followed. The commands are those of \fidopt's command line.}
\label{tab:rules}
\centering
\small
\renewcommand{\arraystretch}{1.05}
\begin{tabularx}{\linewidth}{@{}r@{\hspace{0.6em}}>{\raggedright\arraybackslash}p{0.21\linewidth}>{\raggedright\arraybackslash}X>{\raggedright\arraybackslash}X@{}}
\toprule
 & Rule & Without it & How a reader checks it \\
\midrule
1 & Everything is public & A truth nobody can read is a truth nobody can audit, and its errors are optimized against
all the same. & The corpus, the scorer, the applications and every case-level result are in public repositories. \\
2 & A dataset is rebuilt from its source & Each paper prepares the data its own way, and the scores move with it. &
\code{fidopt verify} compares every file with the published checksums. \\
3 & Test cases are drawn, development cases kept apart & A split chosen by hand can favor a method, and a method
tuned on its test cases is scored too high. & Each descriptor lists the split, and says how it was drawn, with its seed. \\
4 & The ground truth is graded, and can be corrected & A ground truth made by a program rewards the methods that resemble it, and a
wrong truth is learned by all. & The grade and the versions of each truth are in its descriptor; corrections are
public pull requests. \\
5 & Every method starts from the same place & One pair that starts far off decides a dataset's mean. & Each pair's
record gives its points, the distances and the start that was kept. \\
6 & One scorer computes every number & Two implementations of one metric disagree, and a field read in the wrong
convention gives a plausible wrong score. & \code{fidopt table -{}-parity} holds the scorer to the Learn2Reg
organizers' own submissions; \code{fidopt check} holds a method to a known translation. \\
7 & A method is an application at a pinned version & A baseline is reimplemented, or run with settings its authors
never recommended. & The application is public, and each row names the version of the method. \\
8 & Every leaderboard line is a run that anyone can repeat & A number is copied from a table, or comes from a run nobody can
inspect. & \code{fidopt run} computes a line again; each row says what it rests on. \\
9 & A leaderboard conveys its uncertainty & An order within the noise of ten cases is read as a result. & The
case-level rows give every interval and every test result again. \\
10 & People and agents use the same commands & An agent works through a path of its own, and its results cannot be
checked as a person's are. & The commands and the instructions written for agents are in the repository. \\
\bottomrule
\end{tabularx}
\end{table}

\paragraph{3. Test cases are drawn, not chosen, and development cases are kept apart.} A dataset's test cases are
10\% of its independent subjects, at least 10 and at most 30, drawn by a seeded hash; a dataset with fewer subjects
gives what it has, and a test split that the provider released with its ground truth is kept whole. Development cases are
drawn the same way from the rest. A subject may serve several datasets and tasks, and each descriptor names those it shares, but it keeps one side
everywhere: never a test case here and a development case there. The names of both sets are public, so that they can be left out of training. Feedback and
claim are thereby kept apart: a method is tuned on development cases, the command that fetches cases brings no test
case unless asked, and the instructions written for agents have them run the test cases once, at the end, and choose nothing on
them. Since the ground truth is public, this rule keeps training and scoring from being inadvertently mixed; participants are required to refrain from deliberate misuse.

\paragraph{4. The ground truth is graded by who made it, and can be corrected.} Every ground truth carries a grade: made by
experts, found by a program and checked by people, produced by a network, a known deformation applied to images
aligned by construction, or as the provider gives it. The deformation of a test case is drawn with a secret of the
maintainers, the one thing kept back, so that nobody can draw it again and read the answer from it. Except in synthesis, a main leaderboard needs a ground truth made or checked by people; a
ground truth made by a network is ranked apart, and a metric that is a method's own output is removed from that method's
line. The keypoints released with the NLST lung CT pairs of Learn2Reg, for instance, are automatic correspondences
computed with corrField~\cite{hansen2025learn2reg,heinrich2015estimating}, itself a baseline: a landmark error on
them measures agreement with corrField, not accuracy. A ground truth can also be wrong. A reader who finds issues with it can open a
correction for the dataset; an accepted correction becomes a new version of the ground truth, and every result records the
version of the ground truth it was scored against.

\paragraph{5. Every method starts from the same place.} A registration pair that its provider does not deliver
aligned gets one starting alignment, computed from the intensities and written into the moving image's header: a
rotation and a translation, never an affine, so that every deformation is left to the methods. Each start is then
held against the points the ground truth pairs, and redone where it leaves them more than 10 units of the dataset
(millimeters, for most) farther apart than their own best translation does, and more than 1.5 times as far. Of the 1,003 test and development pairs with enough points to judge, 127,
in 22 datasets, were redone. A start redone this way has seen the ground truth's points, for a translation only, and the
pair's record says so.

\paragraph{6. One scorer computes every number.} KonfAI's evaluator, with one configuration a task, scores every method on the measures of Fig.~\ref{fig:tasks}; in
synthesis, the source image as given is the floor every method must beat. Where Learn2Reg defines a metric, the scorer computes it as the organizers' code
does, with the differences stated in the protocol, and reproduces their zero-displacement submissions within
$10^{-4}$ on every metric but the Hausdorff distance, which it computes its own way. A displacement field read with
the wrong sign, axis order or frame gives a plausible wrong score, so the convention of every registration method is checked once, before it joins: on a
known translation of an oblique, anisotropic grid or, for a network that needs anatomy, on a real case. A failed case is a row with its error, and it counts: as the
unregistered pair in registration and as an empty map in segmentation, while a synthesis line with a failed case is
shown and not ranked. Leaving failures out would reward them: in past challenges a quarter of the algorithms that
did not win would have ranked first had they withheld their poorest cases~\cite{maierhein2018why}.

\paragraph{7. A method is an application at a pinned version.} Every method runs as a KonfAI
application~\cite{boussot2025konfai} at a pinned version, with its
authors' documented defaults, and its authors are invited to check how it is run. In registration, where the pairs start aligned, only
the deformable stage is run, except for a network whose default includes an affine one. The application is a port of the method or, for a tool that cannot be ported, a wrapper
that calls it. A port is admitted once its results agree with those of the authors' own code, at the same version
and settings, within that code's run-to-run spread. A container would run a method again as well; a port also puts its steps and settings
in one readable form. The version is part of the method: a release can change what a
tool's defaults do while their values stay the same. The leaderboards rank each method with its general defaults, the same on every dataset.
Dataset-specific settings, tuned for one dataset or task, are shown beside the leaderboard and never ranked with them. A method says what data its weights were trained on, and is not run
on those datasets. Every method is ranked, whatever its license; one whose code, weights or training data are not under an open license has
that license marked beside its line.

\paragraph{8. Every result line is a run that anyone can repeat.} A result line on a leaderboard is a run of the method's
application on the test cases by the maintainers, on a named reference machine. No ranked number is copied from a paper, and
anyone can run the same application on the same cases and compare. Each row, but for the oldest,
records what it rests on: the versions of the method, of KonfAI and of the scorer, the revision of the application, a digest of
the case as it was built, the version of its ground truth, the maintainer machine and the date. A row whose case was rebuilt since is
stale, and its case is run again. A method joins through a pull request on the repository of its task, and a dataset
through one on the corpus, each touching its own folder only.

\paragraph{9. A leaderboard conveys its uncertainty.} Most test sets hold ten to thirty cases, and many orders among
methods are within their noise. Each mean carries its 95\% $t$ interval over the cases. Two lines, neighbors or not, are
shown as not separated, with the places each could hold, when a paired Wilcoxon signed-rank test on their cases
(two-sided, 5\%) does not find the upper one better on the dataset's main measure (the overlap where there are labels, the landmark error where there are none, the mean absolute error in synthesis); under six cases the test cannot
reach 5\%, and every line is tied with all the others. A line's rank on a dataset is the mean of its ranks over the
metrics the dataset ranks. A line that misses cases is shown and not ranked, and so is a registration that does not beat the
unregistered pair. A track ranks, over the datasets that
share a task and a setting, the methods ranked on every one of them, by their mean place; there is no ranking across
tracks.

\paragraph{10. People and agents use the same commands.} Each command gives machine-readable output, and
instructions written for agents describe the loop of Section~\ref{sec:exchange}. What an
agent retains reaches a leaderboard as any method does: as a published application, run on the test cases.

%% file: sections/contents.tex
\section{What \fidopt\ contains}
\label{sec:contents}

\begin{figure}[t]
\centering
\includegraphics[width=\linewidth]{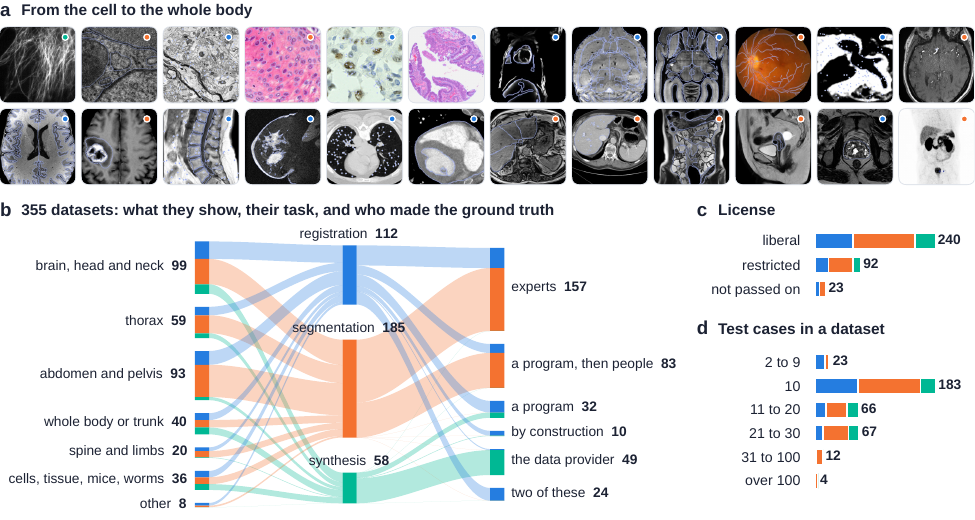}
\caption{\textbf{The initial corpus.} \textbf{a}, Images of 24 of its datasets; the dot is the task, and the pale lines and points are the
ground truth. \textbf{b}, Each dataset, from what it shows to its task and to who made its ground truth; the color is the task.
Two of these: a ground truth made in two of the ways listed, such as landmarks placed by people and labels from a
network. \textbf{c}, What the license allows. Restricted: no commercial use, or only on request. Not passed on: each user builds the cases
from the provider's files. \textbf{d}, Test cases per dataset. Images, all CC BY or CC0, credited in the
descriptors of the datasets, from left to right: BioSR, OpenOrganelle, SNEMI3D, DSB2018, DeepLIIF, colorectal TMA cores, AIMOS, MMB-MRI,
Marmoset STPT, FIVES, Human Bony Labyrinth, Lausanne TOF-MRA; UltraCortex, UTSW-Glioma, SPIDER, Breast-MRI-NACT-Pilot, NLST, A heart for pigs,
TotalSegmentator MR liver segments, HCC-TACE-Seg, MR enterography, Uterine Myoma MRI, Prostate-MRI-US-Biopsy, PSMA-PET-CT-Lesions.}
\label{fig:corpus}
\end{figure}

\paragraph{The corpus.} The corpus, as of December 2026, holds 355 datasets: 112 for registration, 185 for segmentation, and 58 for
synthesis, over 39 anatomies; 39 of the datasets are two-dimensional (Fig.~\ref{fig:corpus}). They hold 6,786 test
cases and 4,679 development cases. The development cases are often only a small part of what a provider releases. For 249 of the datasets, one command builds more of them, or
cases to train on, from the provider's files and in the same format, and never touches the test cases; for the others, the preparation script and its instructions are published. A test set holds 10 cases in the median, from 2 (two released specimens) to 586
(an official test split), and 316 of the 355 hold 10 to 30. The license of 240 datasets allows for liberal use; 92 have restrictions such as commercial use constraints, and the cases of the other 23 are not passed on: each user builds them from the provider's files according to their license. The datasets that were examined and left out are listed beside the
corpus, each with its reason.

\paragraph{The methods.} 74 methods and published variants of them run as applications: 21 for registration, 39 for
segmentation, 8 of them prompted, and 14 for synthesis, among them NiftyReg~\cite{modat2010fast}, ConvexAdam~\cite{siebert2025convexadam}
and uniGradICON~\cite{tian2024unigradicon} for registration, and
TotalSegmentator~\cite{wasserthal2023totalsegmentator} and, from prompts, nnInteractive~\cite{isensee2025nninteractive} for segmentation. The unregistered pair in registration and
the source image as given in synthesis are run as reference lines. This is a start: we began with publicly released methods that are widely used or report strong results, and any other can join through a pull request (rule~8).

\paragraph{The leaderboards.} The leaderboards are at \url{https://fidopt.io}, with the case-level results behind
each line. They hold a first set of lines, more than 1,200 on over 200 of the datasets, computed between October and December 2026. They are a first
state and not a complete grid, and this paper draws no conclusion from them about the methods. Their analysis, and what
can be learned from it, is left to a following paper.

%% file: sections/discussion.tex
\section{Limits and what comes next}
\label{sec:discussion}

\paragraph{The friction that remains.} Not all the friction is gone. Each dataset keeps its provider's license and
access terms: 115 of the 355 datasets have restricted licenses, and 23 of these, whose terms forbid passing their
cases on, have to be fetched from their providers and rebuilt. And someone has to port each method once, which takes the most work for the older ones, and show that the port gives its authors' results.
An agent skill published with KonfAI guides this work: one command compares the port's result with the one the authors' code gives, another runs every feature of the application, and a third checks that \fidopt\ reads its output correctly. A method can be ported to different depths: a tool that cannot be rewritten is called as it is, a full port makes every step readable and adjustable, and most of the applications also run in a browser, on the user's own computer, through KonfAI's Rust engine. The 74
methods of this release are already applications, and nobody has to port them again.

\paragraph{The rules against Goodhart's law.} Manheim and Garrabrant distinguish four ways in which a measure fails
once it is optimized~\cite{manheim2018categorizing}, and each has its form on a leaderboard. \emph{Regressional}:
selecting the best of many scores selects their noise with them, and on ten test cases the first line is in part the
luckiest. The leaderboards say which lines their cases do not separate (rule~9). \emph{Extremal}: a measure that
follows the goal in the ordinary range stops following it at the top, where a gain against a network's labels or
against automatic keypoints is agreement with the tool that made them. A truth made by a
program is ranked apart (rule~4). \emph{Causal}: a score can be raised by a path that does not pass through the goal,
as overlap is without correspondence~\cite{rohlfing2012image}. A registration is scored on landmarks, labels and
regularity together, a metric that is a method's own output is taken out of its line, and every method starts from
the same alignment (rules~4 to~6). \emph{Adversarial}: an optimizer with aims of its own games the measure, by tuning
on the test cases or by learning their answers. Feedback comes from development cases, a method declares what its
weights saw, a line is a run of a published application, and its rows say what they rest on (rules~3, 7 and~8). None
of this suspends the law. The rules make its failures visible and correctable; they do not prevent them.
A benchmark that never changes is a fixed target. \fidopt\ is meant to change, which is what we call a dynamic benchmark: datasets and methods
are added, ground truths are corrected, and each row says which version it was scored on (rule~8). Since every method can be run again, a corrected ground truth or a better metric
can be applied to all of them, the old ones included: the exchange can improve its measure, and not only its methods. Dynabench asks people to write
new examples that the current models get wrong~\cite{kiela2021dynabench}; \fidopt\ grows by whole datasets, which anyone can add.

\paragraph{What has to be trusted.} Every number rests on a few parts: the ground truth, the starting alignments, the draw
of the cases, the port of each method, the scorer and the ranking, and the libraries and machine they run on. Most of it can be inspected
and has its check: a ground truth says who made it and can be corrected, a starting alignment is held
against the ground truth's points, a port is compared with its authors' code (rules~4, 5 and~7). The scorer is the part to strengthen. For
registration it gives the Learn2Reg organizers' numbers on their submissions without displacement, which does not test how a
deformation is read; the segmentation and synthesis metrics follow published definitions~\cite{maierhein2024metrics} and
have no published independent check yet. A second, independent scorer would confirm that the numbers are computed correctly. Whether they support a claim, such as one method being better than another, is a separate question, which a scorer does not answer.

\paragraph{What the rules leave open.} \emph{Open ground truth.} Publishing the ground truth does not stop a method from having
seen a test case~\cite{kapoor2023leakage}, nor an agent from reading one. A paper already asks for this trust: its authors often hold the test cases with their ground truth, and are believed not to have trained on them.
\fidopt\ asks for no more, and gives more to check: a method declares its training data, its application is public, and anyone can run it on new cases. An agent can be held to more than an
author: run it where only the development cases are served, and let someone else run the test once. \fidopt\ keeps the two sets apart, which makes this possible; on an open machine it remains a rule that an honest loop follows. What
remains is detection: any line can be run again, and a gain that appears on the test cases and not on new ones is the
signal to look for, which is one reason the corpus keeps growing. \emph{Small test sets.} Most datasets hold 10 to 30
test cases, 10 in the median, below the median of 20 at which the rankings of challenges are already
fragile~\cite{maierhein2018why}. The leaderboards show which lines their cases cannot
separate, and the test is applied to each pair of lines without correction for their
number: ``not separated'' describes two lines, not a ranking. More cases would reduce chance, not make the sample representative: conclusions have to be drawn across datasets.
\emph{The errors of the ground truth.} The intervals of a leaderboard account for which patients were drawn, not for the errors of their ground truth,
and these errors limit what a score can say. In synthesis, the reference is the patient's real CT, which a registration has aligned with the input image, never perfectly.
Move that same CT by a plausible registration error, and on image metrics it scores about as badly as high-performing networks, sometimes worse, although its anatomy is real~\cite{boussot2026when}.
At that level, a better score can mean that a network has learned the errors of the reference, not that its images are closer to the patient. \fidopt\ gives a dataset a floor, the unregistered pair or the
source image, but does not say how high a perfect method could score.
\emph{The same patients, attempt after attempt.} A method may have been tuned on a dataset long before the dataset joined the
corpus, and a declaration of training data does not say so. A swarm of agents compresses those years into days. Nine agents with unlimited
submissions turned a hidden test into what its authors call a validation set~\cite{wen2026automated}, and the ground truth of \fidopt\ is public.
Of a hundred variants that improve nothing, the best still comes out ahead, by chance alone. The known remedies limit what a hidden test set reveals to those who query
it~\cite{dwork2015reusable,blum2015ladder}; \fidopt\ cannot apply them, and does not count the attempts made before a
submission. What it offers instead is breadth: a method can be run on every dataset it applies to, which tells a lead that rests on one dataset
from a lead that holds on others.
\emph{One setup.} A result holds inside its setup: these cases, this reference, this metric. Sharing the setup makes results comparable, not true elsewhere, and a bias that everyone shares is harder to see. A reference made with
a network, a registration or a tool favors the methods that resemble it, and ours are among them: ImpactSynth was
trained on pairs aligned with IMPACT-Reg, which also aligned the targets of some synthesis datasets of the corpus. A rank also compares methods with the weights they ship, and does not separate an idea from
the data it learned from: in image classification, rankings held
across test sets while all models learned from the same data~\cite{hardt2026emerging}, a condition that \fidopt\ does not meet. Which datasets a benchmark holds also shapes
what counts as progress~\cite{dehghani2021benchmark}, and public datasets are not the population a clinical use meets.
These choices are published so that they can be contested. \emph{Defaults.} Running every method at its authors' general defaults answers how it
performs out of the box, which is what a user gets, but not how well it can perform when tuned for a
task~\cite{jena2024deep}. This is where instrumentation bias remains: defaults that do not suit a dataset, such as a similarity made for one modality on a
pair of two, undervalue the method~\cite{jena2026lumirage}. Dataset-specific settings are shown separately, beside the ranking (rule~7). \emph{Metrics.} Image metrics remain proxies for
what a clinical use needs, and the use decides: a synthetic CT can be good enough to compute a dose and still blur the
structures a segmentation needs~\cite{boussot2026anatomical}. The measure an exchange holds fixed is never the goal itself~\cite{thomas2022reliance}.

\paragraph{Governance and persistence.} \fidopt\ is developed by an organization whose own methods are among those it runs;
they are held to the same rules (Competing interests). Challenge platforms close, leaderboard aggregators go
offline until someone else revives them~\cite{paperswithcode2026papers,rogge2026paperswithcode}, and leaderboards are retired once
saturated~\cite{huggingface2026open}. An exchange
for a field is infrastructure and has to be maintained as such. Fideus Labs is committed to maintaining, evolving, and improving
this frictionless research exchange for biomedical imaging. The corpus, the applications, the scorer and the results are published openly so the resource can outlive its maintainers.

\paragraph{What the frictionless research exchange for biomedical imaging will change.} With the frictionless exchange, a new method arrives with a comparison already made. A reviewer runs a line again instead of
trusting a table. A corrected ground truth reaches all methods, the old ones included. And a researcher's agent can search all night in a setup it did not choose and be judged like anyone else.

%% file: sections/declarations.tex
\section*{Data and code availability}

The corpus is on Hugging Face: the datasets with liberal licenses are in
\url{https://huggingface.co/datasets/fideus-labs/fidopt}, and those under more restrictive terms in
\url{https://huggingface.co/datasets/fideus-labs/fidopt-restrictive}; each dataset keeps its provider's license. The case-level results are at \url{https://huggingface.co/datasets/fideus-labs/fidopt-results} and
\url{https://huggingface.co/datasets/fideus-labs/fidopt-results-restrictive}, and the leaderboards at
\url{https://fidopt.io}. The code of \fidopt, with its protocol, is at \url{https://github.com/fideus-labs/fidopt}
under the Apache-2.0 license, and its documentation at \url{https://docs.fidopt.io}. The methods' applications are at
\url{https://huggingface.co/fideus-labs/fidopt-registration},
\url{https://huggingface.co/fideus-labs/fidopt-segmentation} and
\url{https://huggingface.co/fideus-labs/fidopt-synthesis}; each method keeps the license of its code and of its weights. KonfAI is at \url{https://github.com/fideus-labs/KonfAI}.

\section*{Competing interests}

V.B. and M.M. are with Fideus Labs, which develops \fidopt, KonfAI, the IMPACT-Reg registration presets, and some of the segmentation and synthesis applications that \fidopt\ runs. These methods are held to the same contract and scorer as every other.

\section*{Use of artificial intelligence tools}

The software and a draft of this text were developed with the assistance of Claude (Anthropic). The authors reviewed the code, the data and the text and take responsibility for them.

\section*{Acknowledgments}

This work stands on the datasets and methods released by their authors, credited in each dataset's and method's
descriptor.